\documentclass[10pt,twocolumn,letterpaper]{article}

\usepackage[pagenumbers]{cvpr} 

\usepackage{algorithm}
\usepackage{algpseudocode}
\algrenewcommand\algorithmicrequire{\textbf{Input:}}
\makeatletter
\def\theHALG@line{\thealgorithm.\arabic{ALG@line}}
\makeatother

\AtBeginDocument{\addtocontents{toc}{\protect\setcounter{tocdepth}{-1}}}

\usepackage{multirow}
\definecolor{planPzero}{HTML}{C0392B}
\definecolor{planPone}{HTML}{D35400}
\definecolor{planPtwo}{HTML}{808B96}
\definecolor{planPub}{HTML}{2471A3}

\newcommand{\pub}[2]{\textcolor{black}{\textit{#1}}\textsuperscript{\textcolor{black}{\sffamily\tiny #2}}}
\newcommand{\std}[1]{{\scriptsize\,$\pm$\,#1}}

\definecolor{cvprblue}{rgb}{0.21,0.49,0.74}
\usepackage[pagebackref,breaklinks,colorlinks,allcolors=cvprblue]{hyperref}

\def\confName{CVPR}
\def\confYear{2027}

\title{FGA-WAM: Flexible Grounded Acceleration Across Autoregressive and Non-Autoregressive World Action Models through Joint Video–Action Signals}

\author{
Jinhee Kim\textsuperscript{1} \quad
Seokho Han\textsuperscript{2} \quad
Dongwei Wang\textsuperscript{3} \quad
Yuxi Zheng\textsuperscript{1} \\
Zijia Tang\textsuperscript{1} \quad
Yudong Liu\textsuperscript{1} \quad
Zishan Shao\textsuperscript{1} \quad
Yuzhe Fu\textsuperscript{1} \\
Kang Eun Jeon\textsuperscript{4\dag} \quad
Yiran Chen\textsuperscript{1\dag} \quad
Jong Hwan Ko\textsuperscript{2\dag} \quad
Huanrui Yang\textsuperscript{3\dag} \\[0.6em]
{\normalsize
\textsuperscript{1}Duke University \quad
\textsuperscript{2}Sungkyunkwan University \quad
\textsuperscript{3}University of Arizona} \\
{\normalsize
\textsuperscript{4}Daegu Gyeongbuk Institute of Science and Technology (DGIST)} \\[0.3em]
{\tt\small jinhee.kim@duke.edu}
}

\begin{document}
\maketitle
{\renewcommand{\thefootnote}{}\footnotetext{\textsuperscript{\dag}Corresponding authors.}}
\begin{abstract}
World action models (WAMs) couple video prediction with action generation, but their inference cost remains a major obstacle to high-frequency closed-loop control. 
This bottleneck is particularly pronounced in architectures with separate action experts, where iterative action denoising accounts for 54–77\% of per-call latency. 
Across inference calls, an action block may rederive an update it has already computed when both its input and visual context have changed little. 
We refer to this as \textit{``reasoning redundancy"} and show that detecting it reliably requires jointly accounting for changes in both the action state and visual context.
Based on this observation, we propose Flexible Grounded Acceleration (FGA), which uses a lightweight cross-modal attention fingerprint to identify and skip redundant blocks.
Across four autoregressive and non-autoregressive WAMs, FGA skips 51.6–60.2\% of action-expert blocks while keeping LIBERO success rates within 1.6 percentage points of dense inference. 
FGA achieves up to a 1.45\(\times\) per-chunk speedup with almost no change in closed-loop rollout length, complementing existing visual- and step-level acceleration methods.
\end{abstract}    
\section{Introduction}
\label{sec:intro}

Recent advances in unified multimodal models~\cite{zhou2025transfusion,wang2024emu3,xie2025show,xie2026show,hurst2024gpt,liang2024mixture,deng2025emerging,team2026hy} have enabled understanding of one modality to condition generation in another.
This has motivated their adoption in applications requiring tightly coupled multimodal understanding and generation, such as embodied intelligence, where world action models (WAMs)~\cite{kim2026cosmos, ye2026world, li2026causal, yuan2026fast} bring this design to robot control.
Starting from a pretrained video generator, whose training on videos provides rich physical priors, a WAM predicts the future video of the scene together with the actions that produce it.

\begin{figure}[t]
    \centering
    \includegraphics[width=\linewidth]{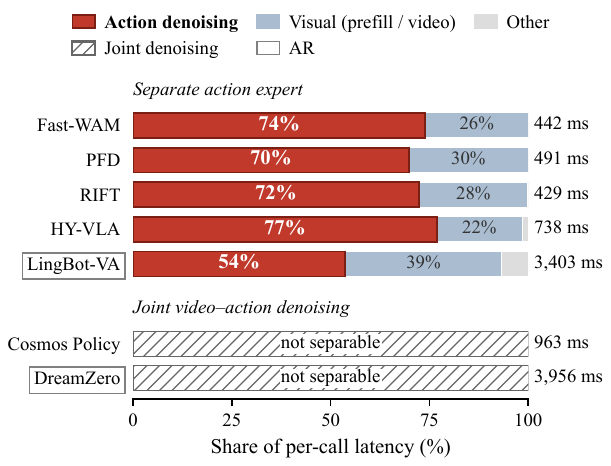}
    \caption{Share of per-call inference latency by phase. 
    All policies run on LIBERO except HY-VLA (RoboTwin~2.0) and DreamZero (DROID).}
    \label{fig:latency_breakdown}
\end{figure}

Some WAMs denoise video and actions jointly in a shared diffusion transformer~\cite{kim2026cosmos, ye2026world}, while others pair the video backbone with a separate action expert~\cite{li2026causal,yuan2026fast}.
The visual context may be constructed autoregressively (AR), as in LingBot-VA~\cite{li2026causal}, or
non-autoregressively, as in Fast-WAM and its variants~\cite{yuan2026fast, fang2026pfd, zhang2026keep}.
Across these designs, high inference cost remains an obstacle to closed-loop control and real-world deployment.

Existing WAMs make different architectural trade-offs to reduce inference cost. 
Joint-denoising policies can reduce visual and action costs together; DreamZero-Flash~\cite{ye2026world}, for example, learns decoupled noise schedules that permit fewer denoising steps for both modalities.
For separate-expert WAMs, past works have primarily reduced the cost of constructing the visual context. 
LingBot-VA~\cite{li2026causal} partially denoises the predicted video, Fast-WAM~\cite{yuan2026fast} removes future-video generation at test time, PFD~\cite{fang2026pfd} distills its future-conditioned benefit into a small adapter, and RIFT~\cite{zhang2026keep} replaces iterative video denoising with a single prefill pass. 
These designs optimize the visual phase while leaving the separate action expert largely unchanged, exposing action generation as the remaining bottleneck, up to 77\% of per-call latency (\cref{fig:latency_breakdown}). 

\begin{figure}[t]
    \centering
    \includegraphics[width=0.80\linewidth]{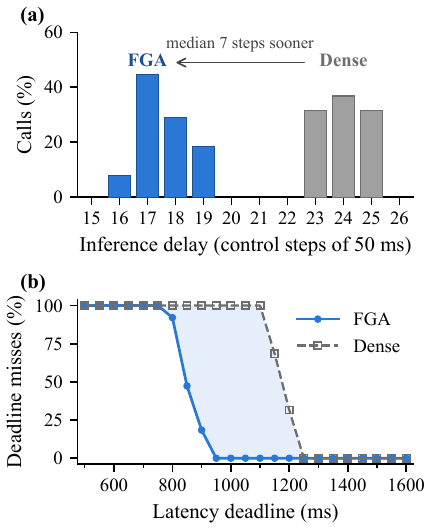}
    \caption{\textbf{(a)} Inference delay and \textbf{(b)} replanning-deadline misses of Fast-WAM with FGA skipping and with dense inference on a single NVIDIA TITAN RTX.}
    \label{fig:replanning}
\end{figure}

Reducing action phase latency is critical for closed-loop control. Per-call latency places a bound on the replanning frequency, and on how quickly the robot can respond to changes in its environment. 
This limitation cannot be avoided simply by predicting longer action chunks: executing more actions between calls amortizes inference cost, but also commits the robot to more actions before it can incorporate new visual feedback. 
On a single NVIDIA TITAN RTX, for example, dense Fast-WAM cannot sustain a 1Hz replanning rate (\cref{fig:replanning}).
Moreover, the compute available to a deployed policy varies across hardware platforms and can fluctuate during operation, \eg, when an onboard GPU is shared with perception or planning modules. 
Action acceleration should therefore provide an adjustable latency--accuracy trade-off at deployment time, allowing the policy to adapt its computation to the available budget without retraining.


One approach to accelerating the action phase is to reduce the number of denoising steps through distillation. Flash-WAM~\cite{akbari2026flash} and RealtimeWAM~\cite{lv2026realtimewam}, for example, use consistency distillation to generate actions in fewer steps. However, this requires substantial retraining (30k iterations on 16 H100 GPUs for RealtimeWAM) and fixes the denoising step count at runtime.
Alternatively, C$^3$ache~\cite{zhao2026c} caches the residual of the action expert at selected denoising steps and reuses it in later inference chunks. 
However, its cached step range and refresh interval are fixed in advance rather than conditioned on changes in the current visual and action states, and its published evaluation focuses on non-AR policies~\cite{yuan2026fast}. 

Together, these limitations motivate a more adaptive approach to accelerating the action phase of existing policies. Designing such an approach is challenging for two reasons.
First, closed-loop success depends directly on action quality.
Errors of the action expert accumulate over denoising steps and over the rollout.
Second, the action expert is launch-bound: each denoising step passes only tens of action tokens through all of its blocks, so its latency is determined by kernel launches.
Techniques that reduce work along the token axis, therefore leave this latency largely unchanged.

Meaningful speedups therefore require avoiding redundant computation, together with the associated kernel launches. 
Each action block grounds its update through cross-modal attention to the video tokens. 
When both the block input and predicted video have changed little, the block tends to rederive an update that it has already computed, a block-level phenomenon we call \emph{redundancy in reasoning}. 
Motivated by these observations, and inspired by cross-chunk block caching in video world models~\cite{zeng2026x}, we propose Flexible Grounded Acceleration (FGA), which selectively reuses block computations across chunks.
Rather than following a fixed reuse schedule, FGA grounds its decisions in changes to the current action state and visual context.
A deployment-time controller allows one skip-robust checkpoint, obtained through light fine-tuning, to operate across latency budgets. 
By leaving the visual phase and denoising schedule unchanged, FGA complements existing visual-phase accelerators.

In summary, our contributions are as follows:
\begin{itemize}
    \item We identify \emph{redundancy in reasoning} in action experts and show that detecting it reliably requires accounting for changes in both the action state and visual context.

    \item We introduce FGA, a context-adaptive block-skipping method that uses a lightweight cross-modal fingerprint to detect this redundancy and extrapolates skipped block residuals from cached computations.

    \item We employ a deployment-time controller that allows a single checkpoint to serve different compute budgets. Across four AR and non-AR WAMs, FGA skips action-expert cells on LIBERO while remaining within 1.6 percentage points of dense inference.
\end{itemize}


\section{Related Works}
\label{sec:relatedworks}

\subsection{World Action Models (WAM)}
\label{sec:related_wam}

Generalist robot policies~\cite{kim2024openvla,intelligence2025pi_,zhang2026hy} typically build on pretrained vision-language models, whereas video-based policies~\cite{hu2024video,du2023learning,guo2026video} exploit physical priors learned by video generators. 
World action models (WAMs) combine video modeling with action prediction, but follow different inference architectures. 
Cosmos Policy~\cite{kim2026cosmos} and DreamZero~\cite{ye2026world} jointly denoise video and actions in a shared transformer, whereas LingBot-VA~\cite{li2026causal} and Fast-WAM~\cite{yuan2026fast} use a separate iterative action expert whose action tokens attend to visual context. 
Within this separate-expert family, we use \emph{autoregressive} (AR) and \emph{non-autoregressive} (non-AR) specifically to describe visual-context construction: LingBot-VA causally updates its context through predicted video and observation history, while Fast-WAM avoids iterative future-video generation and obtains context from a visual prefill; PFD and RIFT modify this non-AR visual stage while retaining the same action-expert phase. 
FGA targets this shared phase, requiring access to its visual-conditioning representation. It therefore applies across AR and non-AR WAMs with separate action experts. 

\subsection{WAM Acceleration}
\label{sec:related_accel}

Existing WAM acceleration methods target either visual-context construction or action generation.
Fast-WAM~\cite{yuan2026fast}, PFD~\cite{fang2026pfd}, and RIFT~\cite{zhang2026keep} reduce the non-AR visual phase, while LingBot-VA~\cite{li2026causal} reduces the AR visual cost through partial denoising.
X-Cache~\cite{zeng2026x} likewise targets the video phase by caching block residuals across chunks for few-step AR driving world models.
On the action phase, Light-WAM~\cite{li2026light} replaces iterative denoising with a regression head, whereas Flash-WAM~\cite{akbari2026flash} and RealtimeWAM~\cite{lv2026realtimewam} distill action generation to a fixed number of steps. 
Alternatively, C$^3$ache~\cite{zhao2026c} provides training-free acceleration by reusing the action-expert residual at selected denoising steps with a fixed cache range and refresh interval. 
FGA targets a complementary goal: context-adaptive acceleration across both AR and non-AR WAMs. 
It evaluates reuse at the level of individual action-expert blocks using changes in their action input and visual-conditioning representation.
Because FGA leaves visual-context construction and the action-denoising schedule unchanged, it applies orthogonally to both AR and non-AR WAMs.


\section{Methodology}
\label{sec:method}

We propose \textit{Flexible Grounded Acceleration} (FGA), which replaces redundant block computations with outputs predicted from earlier rollout chunks, regardless of whether visual context is constructed autoregressively or not.
\Cref{sec:preliminaries} introduces the inference structure, \cref{sec:motivation} motivates the design, and \cref{sec:skip_eval,sec:skip_train} describe inference-time skipping and skip-robust finetuning.

\subsection{Preliminaries}
\label{sec:preliminaries}

At each inference call $c$, a WAM~\cite{li2026causal,yuan2026fast} receives the latest observation and returns an action chunk for execution.
The action expert denoises the chunk over $T$ steps, each consisting of $L$ transformer blocks.
We index one such cell by $(c,t,b)$ and write
\begin{equation}
    y_{c,t,b}
    = B_b\!\left(x_{c,t,b};\,V_c,t\right),
\end{equation}
where $x_{c,t,b}$, $y_{c,t,b}$ is the block input and output; and $V_c$ denotes the visual context presented to the action expert.
For LingBot-VA, $V_c$ contains the predicted video and causal visual history; for the Fast-WAM family, it contains observation-derived prefill or anticipated KV features.

\subsection{Motivation}
\label{sec:motivation}

\paragraph{Why skip blocks?}
Many acceleration methods for transformers reduce work along the token axis, through token pruning and merging, sparse attention, or KV-cache compression~\cite{wang2021spatten, kong2022spvit, bolya2022token, cai2024pyramidkv}.
While these methods pay off when a forward pass is compute-bound, for the action expert where each denoising step processes only tens of action tokens through all $L$ blocks, the latency of a forward pass is determined by the number of kernels it launches and the weights it reads.
As \Cref{tab:launch} shows, token-level compression leaves the number of kernel launches unchanged, whereas block skipping reduces it directly.
FGA therefore skips computation at the granularity of whole blocks.

\begin{table}[!h]
  \caption{\textbf{Token-level \vs block-level savings.} Latency of one action denoising step of LingBot-VA on one NVIDIA TITAN RTX. 
  }
  \label{tab:launch}
  \centering
  \footnotesize
  \setlength{\tabcolsep}{3pt}
  \begin{tabular}{@{}lcccc@{}}
    \toprule
    Method & FLOPs & Kernels & Latency (ms) & Speedup \\
    \midrule
    Dense (1.50 TFLOP) & 1.000 & 3{,}734 & 353.2 & 1.00$\times$ \\
    \midrule
    \multicolumn{5}{@{}l}{\textit{Token level}} \\
    \quad Prune 8/16 action tokens & 0.902 & 3{,}747 & 351.1 & 1.01$\times$ \\
    \quad Keep 25\% of history KV & 0.997 & 3{,}791 & 346.4 & 1.02$\times$ \\
    \midrule
    \multicolumn{5}{@{}l}{\textit{Block level}} \\
    \quad Skip blocks 1--3 & 0.903 & 3{,}365 & 319.7 & 1.10$\times$ \\
    \quad Skip blocks 1--15 & 0.516 & 1{,}901 & 182.5 & 1.94$\times$ \\
    \bottomrule
  \end{tabular}
\end{table}

\begin{figure}[t]
    \centering
    \includegraphics[width=\linewidth]{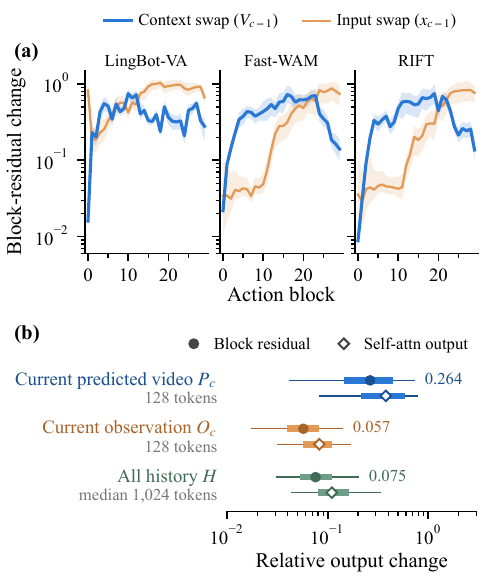}
    \caption{Change of the action blocks' outputs on LIBERO-10.
    $\Delta_{\mathrm{res}}$ is the relative change of the block residual. 
    \textbf{(a)} Lines mark the median $\Delta_{\mathrm{res}}$ over each action block cells for context/input-swap.
    \textbf{(b)} One part of the video KV of LingBot-VA is removed. Each label names the removed part. 
    }
    \label{fig:video_kv_split}
\end{figure}

\paragraph{What drives the action blocks?}
An action block is jointly driven by its action-token input $x_{c,t,b}$ and its visual context $V_c$. 
To separate their effects, we run each cell with one input taken from the previous call. 
The \emph{context swap} keeps the current block input but replaces $V_c$ with $V_{c-1}$, whereas the \emph{input swap} keeps $V_c$ but replaces the block input with that from call $c-1$. 
\Cref{fig:video_kv_split}(a) shows that the relative importance between both swaps varies across blocks and policies. 
Thus, similarity in the action input alone does not imply a similar block output when the visual context has changed, and vice versa. 
A reliable fingerprint must therefore characterize the action input and visual context jointly.

For LingBot-VA, the visual context contains the current predicted video $P_c$, the current observation $O_c$, and the preceding visual history $H$. 
To determine which component best captures the visual information driving the action blocks, we fix the block input, remove one component from the video KV, and recompute the block output. 
As shown in \Cref{fig:video_kv_split}(b), removing $P_c$ changes the block residual $4.6\times$ more than removing $O_c$ and $3.5\times$ more than removing $H$, despite $H$ containing $8\times$ more tokens.
Removing $P_c$ also produces the largest change in most of the action blocks, which we further analyze in the Appendix.

Together, these findings identify an axis of redundancy specific to WAMs. 
In every action block, the action tokens attend to $V_c$, and we view this cross-modal attention as the step in which the policy grounds its action in its understanding of the scene. 
When neither the action state nor $V_c$ has changed substantially from an earlier chunk, the block re-derives an update that it has already computed. 
We refer to this as \emph{redundancy in reasoning}.
FGA exploits this redundancy using a fingerprint derived from cross-modal attention, making its skip decision sensitive to changes in both the block input and $V_c$.


\begin{figure*}[t]
    \centering
    \includegraphics[width=\textwidth]{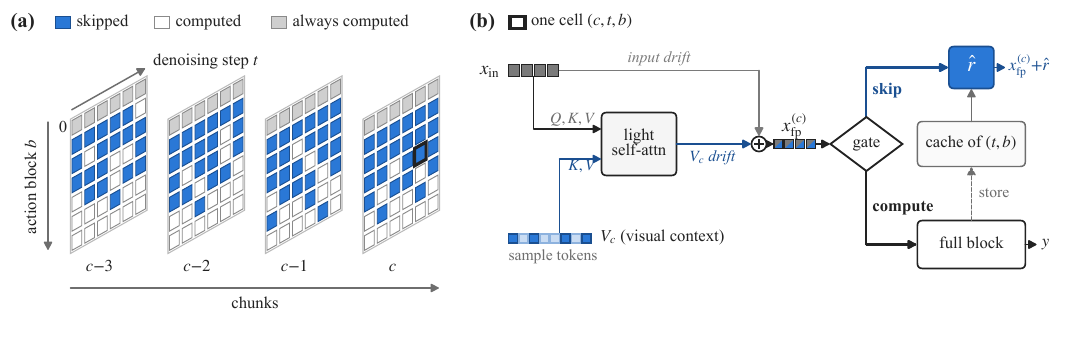}
    \caption{\textbf{(a)} Each grid holds the cells (action denoising step $t$, action block $b$) of one chunk. \textbf{(b)} For one cell, the fingerprint $x_{\mathrm{fp}}$ adds a light self-attention over sampled tokens of the visual context $V_c$ to the block input, so it tracks both input drift and $V_c$ drift. 
    }
    \label{fig:skip_method}
\end{figure*}

\subsection{Grounded skip evaluation}
\label{sec:skip_eval}

FGA decides whether to run the block or to predict its output for every cell in a chunk (\cref{fig:skip_method}).
For each cell, it caches a lightweight \emph{fingerprint} and the block residual from the cell's most recent computations.
A \emph{gate} compares the current fingerprint with the most recent cached one.
If the gate passes, a \emph{predictor} extrapolates the block residual from the cache and the block is skipped; otherwise, the block runs.
Once per chunk, a \emph{controller} shifts the gate threshold so that the realized skip rate tracks a target.

\paragraph{Grounded fingerprint.}
The gate requires a signal that is sensitive to changes in both the block input and the visual conditioning.
We construct the fingerprint from a policy-specific set of visual-conditioning tokens: predicted-video tokens for LingBot-VA, current-observation tokens for Fast-WAM and PFD, and learned anticipation tokens for RIFT.
\begin{equation}
    x_{\mathrm{fp}} = x + g_{\mathrm{msa}} \odot W_o\, \mathrm{Attn}\big(q,\, [\tilde{K}; K],\, [\tilde{V}; V]\big).
    \label{eq:fingerprint}
\end{equation}
Here $q$, $K$ and $V$ are the queries, keys and values of the action tokens, and $W_o$ and $g_{\mathrm{msa}}$ are the block's output projection and timestep-dependent self-attention gate. $\tilde{K}$ and $\tilde{V}$ are the cached keys and values of $M$ evenly spaced tokens of $V_c$ at block $b$, and $[\cdot\,;\cdot]$ concatenates along the token axis.
Unlike X-Cache~\cite{zeng2026x}, whose signal is based only on block-input similarity, FGA explicitly incorporates visual conditioning. 
This is critical for action experts, where context drift can change the block output even when the action input remains unchanged (\cref{fig:video_kv_split}(a)).

\paragraph{Skip gate.}
The gate scores the current fingerprint against the cached one with two cosine similarities,
\begin{equation}
    s = \min\big( \cos(\mathrm{vec}\, x_{\mathrm{fp}},\, \mathrm{vec}\, x_{\mathrm{fp}}^{(j)}), 
    \, \cos(\bar{x}_{\mathrm{fp}},\, \bar{x}_{\mathrm{fp}}^{(j)}) \big),
    \label{eq:gate_score}
\end{equation}
where $(x_{\mathrm{fp}}^{(j)}, r^{(j)})$ denotes the cached fingerprint and block residual of the cell's most recent computation $j$; $\mathrm{vec}$ flattens all tokens into one vector; and $\bar{x}$ averages over tokens.
The first term is sensitive to changes in individual tokens, and the second to a shift of the chunk as a whole.
The cell is skipped when it satisfies the gate below:
\begin{equation}
    s \ge \max\big(\tau_{\mathrm{floor}},\, \text{EMA}_s - \delta\big) + \omega,
    \label{eq:gate_threshold}
\end{equation}
where $\text{EMA}_s$ is an exponential moving average of the cell's past scores; $\delta$ is a margin; $\tau_{\mathrm{floor}}$ is an absolute floor; and $\omega$ is the controller's bias. 

The bias $\omega$ shifts the thresholds of all cells by the same amount and thereby sets the operating point.
After each chunk $c$, FGA updates $\omega$ from the realized skip rate $\rho_c$ toward a target $\rho^\star$:
\begin{equation}
    \omega \leftarrow \operatorname{clip}\big(\omega + \eta_\omega (\rho_c - \rho^\star),\, -\Omega,\, \Omega\big).
    \label{eq:controller}
\end{equation}
Skipping more than the target raises all thresholds, and skipping less lowers them.
Changing $\rho^\star$ requires no retraining, and a single fine-tuned checkpoint runs at a range of skip targets.

\paragraph{Residual predictor.}
On a skip, FGA predicts the block residual with respect to the fingerprint, by secant extrapolation from two cached real computations:
\begin{align}
    \hat{r} &= g_0\, r^{(j)} + g_1\, \beta\, \big(r^{(j)} - r^{(j-1)}\big), \label{eq:secant}\\
    \beta &= \operatorname{clip}\Big( \frac{\langle d,\, d^{(j)} \rangle}{\|d^{(j)}\|^2},\, 0,\, \beta_{\max} \Big), \label{eq:secant_beta}
\end{align}

where $d$ is the change in the fingerprint since the cell's last computation and $d^{(j)}$ is its change between the cell's last two computations.
The block output is then $\hat{y} = x_{\mathrm{fp}} + \hat{r}$.
The coefficient $\beta$ measures how far the fingerprint has moved along the direction of its previous change, in units of that change.
If it has not moved along this direction ($\beta = 0$), the predictor reuses the cached residual; if it has moved by the full previous change ($\beta = 1$), the predictor also extrapolates the residual by its last change.
The gains $g_0$ and $g_1$ are learned for every cell during fine-tuning (\cref{sec:skip_train}) and are initialized to one.

\begin{table*}[t]
  \caption{\textbf{LIBERO results.} Success rate (SR, \%) of each policy reported as mean\,$\pm$\,std over three seeds, per suite ($500$ trials per seed). The mean over the four suites (Avg., $2{,}000$ trials per seed). TFLOPs is the compute of one inference call, at the row's skip rate.}
  \label{tab:main}
  \centering
  \small
  \setlength{\tabcolsep}{5pt}
  \begin{tabular}{@{}cllccccccc@{}}
    \toprule
     & & & \multicolumn{5}{c}{LIBERO} & Skip & TFLOPs \\
    \cmidrule(lr){4-8}
    Regime & Policy & Setting & Spatial & Object & Goal & Long & Avg. & (\%) & per call \\
    \midrule
    \multirow{4}{*}{\rotatebox[origin=c]{90}{AR}} & \multirow{4}{*}{LingBot-VA} & Dense & 96.5\std{0.8} & 99.2\std{0.2} & 96.3\std{1.4} & 96.7\std{0.3} & 97.20\std{0.13} & -- & 37.58 \\
      & & C$^3$ache [4,9], $\tau{=}0$ & 91.5\std{6.0} & 85.7\std{8.5} & 80.8\std{5.2} & 92.2\std{4.6} & 87.55\std{5.10} & 51.29 & 30.15 \\
      & & C$^3$ache [3,9], $\tau{=}4$ & 92.5\std{2.5} & 92.9\std{1.1} & 82.1\std{1.7} & 84.0\std{5.0} & 87.87\std{1.22} & 46.12 & 30.90 \\
      & & FGA & 94.9\std{1.7} & 98.8\std{0.7} & 95.5\std{1.4} & 93.4\std{1.4} & 95.65\std{0.46} & 51.55 & 30.10 \\
    \midrule
    \multirow{9}{*}{\rotatebox[origin=c]{90}{Non-AR}} & \multirow{3}{*}{Fast-WAM} & Dense & 97.3\std{0.3} & 99.6\std{0.3} & 96.8\std{1.2} & 93.5\std{1.5} & 96.78\std{0.21} & -- & 2.55 \\
      & & C$^3$ache [0,7], $\tau{=}4$ & 97.3\std{0.8} & 98.9\std{0.2} & 97.1\std{0.8} & 93.2\std{1.7} & 96.60\std{0.52} & 	57.85 & 1.94 \\
      & & FGA & 97.1\std{0.5} & 99.5\std{0.2} & 97.1\std{0.8} & 92.3\std{1.0} & 96.48\std{0.56} & 58.65 & 2.11 \\
    \cmidrule(l){2-10}
      & \multirow{3}{*}{PFD} & Dense & 98.1\std{0.4} & 99.3\std{0.1} & 97.8\std{0.2} & 95.7\std{0.2} & 97.73\std{0.10} & -- & 2.55 \\
      & & C$^3$ache [0,7], $\tau{=}4$ & 99.1\std{0.3} & 99.6\std{0.3} & 98.0\std{0.4} & 94.8\std{0.4} & 97.87\std{0.16} & 57.72 & 1.94 \\
      & & FGA & 97.9\std{0.5} & 99.3\std{0.1} & 98.1\std{0.4} & 96.1\std{0.7} & 97.83\std{0.15} & 57.92 & 2.11 \\
    \cmidrule(l){2-10}
      & \multirow{3}{*}{RIFT} & Dense & 99.1\std{0.1} & 99.8\std{0.3} & 98.3\std{0.5} & 98.3\std{0.6} & 98.88\std{0.06} & -- & 4.25 \\
      & & C$^3$ache [0,7], $\tau{=}4$ & 99.3\std{0.3} & 99.7\std{0.1} & 98.1\std{0.6} & 96.9\std{0.6} & 98.48\std{0.33} & 57.72 & 3.64 \\
      & & FGA & 98.8\std{0.8} & 99.8\std{0.0} & 97.9\std{0.3} & 96.5\std{0.5} & 98.27\std{0.25} & 60.24 & 3.79 \\
    \bottomrule
  \end{tabular}
\end{table*}

\subsection{Skip-robust fine-tuning}
\label{sec:skip_train}

Errors of skipped blocks accumulate across denoising steps and can derail a closed-loop rollout. We therefore fine-tune the policy with the gate in the loop, so that it learns to tolerate skips at runtime.


\paragraph{Training on chunk sequences.}
The gate compares a chunk with earlier chunks of the same rollout, so we train on sequences of chunks rather than on independent samples.
All chunks of a micro-batch share one action denoising step $t$, drawn uniformly from the $T$ inference steps, and one action noise sample.
With probability $0.5$, a micro-batch is a \emph{skip micro-batch}; the others run densely.
The starting model serves as a dense teacher, and the distillation loss $\mathcal{L}_{\mathrm{dist}}$ replaces the flow-matching targets of both the video and the action stream with the teacher's dense predictions.
Only the self-attention layers are trained, and all other weights are frozen.

\paragraph{Straight-through gate.}
Since the hard skip decision is non-differentiable, we pair each \emph{candidate} cell with a soft skip probability during training:
\begin{equation}
    p = \sigma\big( (s - \tau) / \kappa \big),
    \label{eq:soft_gate}
\end{equation}
where $s$ is the gate score of \cref{eq:gate_score}; $\tau$ is the threshold; and $\kappa$ is a temperature.
The forward pass thus uses exactly the inference-time decision, and the backward pass gives the skip probability the gradient
\begin{equation}
    \frac{\partial \mathcal{L}}{\partial p} = \Big\langle \frac{\partial \mathcal{L}}{\partial \tilde{y}},\, \hat{y} - y \Big\rangle.
    \label{eq:st_grad}
\end{equation}
where $y$ and $\hat{y}$ is the the dense and predicted outputs, respectively.
Gradient descent lowers $p$ when moving the output toward the prediction would increase the loss, and raises it otherwise.

\paragraph{Skip-rate constraint.}
To reach the target skip rate, we regularize using a soft skip rate $\tilde{\rho}$, the mean of $p$ over all candidate cells of the micro-batch, pooled over blocks.
We require $\tilde{\rho} \ge \rho^\star$ and enforce it with a Lagrange multiplier $\lambda \ge 0$, which is updated every skip micro-batch:
\begin{align}
    \mathcal{L}_{\mathrm{rate}} &= \lambda\, (\rho^\star - \tilde{\rho}), \label{eq:rate_loss}\\
    \lambda &\leftarrow \max\big(0,\, \lambda + \eta_\lambda (\rho^\star - \tilde{\rho})\big). \label{eq:dual_ascent}
\end{align}
While the soft rate stays below the target, $\lambda$ grows and pushes the skip probabilities up.
Once the target is met, $\lambda$ shrinks toward zero, so the constraint does not push the rate further.

The pooled constraint does not control where the skips fall.
The model could meet it by skipping almost every block in some chunks and none in others, which would make the latency of individual calls uneven and a fixed replanning deadline harder to meet.
We therefore penalize the variance of the per-chunk soft skip rates,
\begin{equation}
    \mathcal{L}_{\mathrm{bal}} = \operatorname{Var}_i\big( \tilde{\rho}_i \big),
    \label{eq:balance}
\end{equation}
where $\tilde{\rho}_i$ is the mean of $p$ over the candidate cells of chunk $i$, across all blocks.
The gradient of this term sums to zero over the chunks, so it moves skips between chunks without changing the pooled rate.

\paragraph{Overall objective.}
Each micro-batch holds $n$ consecutive chunks of one demonstration episode, and its $i$-th sample plays the role of chunk $i$ of a deployed rollout. A skip micro-batch minimizes:
\begin{equation}
    \mathcal{L} = \mathcal{L}_{\mathrm{dist}} + \lambda\, (\rho^\star - \tilde{\rho}) + \mu\, \mathcal{L}_{\mathrm{bal}},
    \label{eq:objective}
\end{equation}
and a dense micro-batch minimizes $\mathcal{L}_{\mathrm{dist}}$ alone.
The optimizer updates the self-attention parameters and the secant gains, and $\lambda$ follows \cref{eq:dual_ascent}.

\section{Experiments}
\label{sec:experiments}

\begin{table*}[t]
  \caption{\textbf{Out-of-distribution results.} Success rate (SR, \%) of each base policy run dense, with C$^3$ache and with FGA on LIBERO-Plus and LIBERO-Pro.
  LIBERO-Plus columns give the SR under each of its seven perturbation dimensions, and Total is the SR over all variants.
  Skip is the fraction of all cells that the method skips on each benchmark.
  }
  \label{tab:liberopro}
  \centering
  \footnotesize
  \setlength{\tabcolsep}{3pt}
  \begin{tabular}{@{}ll ccccccccc c cccccc@{}}
    \toprule
     & & \multicolumn{9}{c}{LIBERO-Plus} & & \multicolumn{6}{c}{LIBERO-Pro} \\
    \cmidrule(lr){3-11} \cmidrule(lr){13-18}
    Policy & Setting & Camera & Robot & Lang. & Light & Backgr. & Noise & Layout & Total & Skip (\%) & & Obj. & Pos. & Sem. & Task & Avg. & Skip (\%) \\
    \midrule
    \multirow{3}{*}{LingBot-VA} & Dense & 69.9 & 89.0 & 87.5 & 91.3 & 81.3 & 77.6 & 81.5 & 82.2 & -- & & 85.1 & 3.1 & 96.6 & 25.0 & 52.4 & -- \\
      & C$^3$ache [4,9], $\tau{=}0$ & 63.9 & 79.0 & 81.3 & 83.1 & 69.5 & 67.9 & 77.0 & 74.3 & 51.9 & & 79.7 & 2.0 & 90.8 & 24.5 & 49.2 & 58.1 \\
      & FGA & 63.5 & 84.5 & 86.5 & 86.3 & 76.5 & 69.6 & 80.3 & 77.8 & 56.1 & & 82.7 & 2.6 & 95.5 & 25.4 & 51.5 & 59.3 \\
    \midrule
    \multirow{3}{*}{Fast-WAM} & Dense & 16.7 & 45.4 & 67.5 & 80.1 & 52.8 & 38.4 & 61.0 & 50.2 & -- & & 78.4 & 0.8 & 83.4 & 15.7 & 44.6 & -- \\
      & C$^3$ache [0,7], $\tau{=}4$ & 16.6 & 44.3 & 67.3 & 82.6 & 51.5 & 36.5 & 60.9 & 49.8 & 59.4 & & 77.6 & 0.9 & 83.0 & 15.4 & 44.2 & 59.4 \\
      & FGA & 15.4 & 44.5 & 67.4 & 78.9 & 51.3 & 36.6 & 60.1 & 49.1 & 64.5 & & 78.0 & 0.6 & 81.4 & 16.1 & 44.0 & 65.0 \\
    \bottomrule
  \end{tabular}
\end{table*}

\subsection{Experimental setup}
\label{sec:exp_setup}

\paragraph{Implementation details.}
We apply FGA to four WAMs with separate action experts: the AR policy LingBot-VA~\cite{li2026causal} and three non-AR policies; Fast-WAM~\cite{yuan2026fast}, PFD~\cite{fang2026pfd}, and RIFT~\cite{zhang2026keep}.
On RoboTwin~2.0, we also apply it to HY-VLA~\cite{zhang2026hy} which uses a VLM rather than a generative video backbone.
FGA always computes the first blocks and every cell of the first two calls of an episode.
We compare against dense inference and C\(^3\)ache, which reuses the full stack residual over a fixed denoising-step range, refreshing every \(\tau\) chunks. 
Each checkpoint finetunes only its self-attention layers for 1k iterations, for under 10\,h on two H200 per suite.
Further ablations are shown in the Appendix due to limited space.

\paragraph{Benchmarks.}
We use four simulation benchmarks:
\begin{itemize}
    \item \textbf{LIBERO}~\cite{liu2023libero} consists of four 10-task suites: Spatial, Object, Goal, and Long. For each seed, we run 50 trials per task, totaling 500 per suite and 2,000 overall.
    \item \textbf{LIBERO-Plus}~\cite{fei2026libero} evaluates robustness across 10,030 variants of LIBERO tasks, covering changes in viewpoint, robot initialization, language instruction, lighting, background texture, sensor noise, and object layout.
    \item \textbf{LIBERO-Pro}~\cite{zhou2025libero} tests whether policies generalize across four perturbation categories: Object, Position, Semantic, and Task.
    \item \textbf{RoboTwin~2.0}~\cite{chen2025robotwin} contains 50 bimanual manipulation tasks.
    We evaluate each task over 100 trials in both clean (Clean) and domain-randomized (Rand.) scenes.
\end{itemize}

\subsection{Main results}
\label{sec:main_results}

\paragraph{Cross-regime performance on LIBERO.}
At a controller target of 60\%, FGA skips 51.6--60.2\% of action-expert cells while remaining within 1.6 pp of dense inference across both AR and non-AR policies (\cref{tab:main}).
On the non-AR Fast-WAM family~\cite{yuan2026fast, fang2026pfd, zhang2026keep}, C\(^3\)ache remains within 0.4 pp of dense inference, making the two methods comparable in terms of success rate.
On the AR LingBot-VA policy, however, C\(^3\)ache falls 9.3--9.7 pp below dense inference, whereas FGA improves over the corresponding C\(^3\)ache configurations by 7.8--8.1 pp.
As further analyzed in the Appendix, fixed cross-chunk reuse is effective when residuals remain stable, as in the Fast-WAM family, but is less effective on LingBot-VA.
These results show that FGA's context-adaptive decisions are more reliable across different regimes.

\begin{table}[t]
  \caption{\textbf{RoboTwin~2.0 results.} Success rate (SR, \%) of each policy over $50$ tasks $\times$ $100$ trials in Clean and Randomized scenes. 
  \textit{Italicized} numbers are taken from the original papers.
  }
  \label{tab:robotwin}
  \centering
  \small
  \setlength{\tabcolsep}{5pt}
  \begin{tabular}{@{}llccc@{}}
    \toprule
    Policy & Setting & Clean & Rand. & Skip (\%) \\
    \midrule
    \multirow{2}{*}{LingBot-VA} & Dense & \pub{92.93}{} & \pub{91.55}{} & -- \\
      & FGA & 89.80 & 89.34 & 43.86 \\
    \midrule
    \multirow{4}{*}{Fast-WAM} & Dense & \pub{91.88}{} & \pub{91.78}{} & -- \\
      & C$^3$ache [0,6], $\tau{=}4$ & 91.70 & 91.20 & 49.70 \\
      & C$^3$ache [0,7], $\tau{=}4$ & 89.84 & 88.96 & 56.90 \\
      & FGA & 90.72 & 90.68 & 	51.19 \\
    \midrule
    \multirow{2}{*}{HY-VLA} & Dense & \pub{90.90}{} & \pub{90.10}{} & -- \\
      & FGA & 87.46 & 87.18 & 55.87 \\
    \bottomrule
  \end{tabular}
   
\end{table}

\paragraph{Robustness under distribution shift.}
\cref{tab:liberopro} evaluates whether the model's tolerance to skipping, learned from in-distribution data, generalizes to out-of-distribution (OOD) perturbations.
On LingBot-VA, FGA reaches 77.8\% overall SR on LIBERO-Plus, compared with 74.3\% for C\(^3\)ache. On LIBERO-Pro, FGA remains within 0.9 pp of dense inference and exceeds C\(^3\)ache by 2.3 pp.
Under distribution shift, FGA retains substantially more of the AR policy’s performance than fixed full-stack reuse.
On Fast-WAM, both acceleration methods remain close to dense inference. FGA also skips more cells than C\(^3\)ache in these evaluations. 
Overall, the results show that tolerance learned from in-distribution data largely generalizes to OOD perturbations across both policy families.

\begin{figure}[t]
    \centering
    \includegraphics[width=\linewidth]{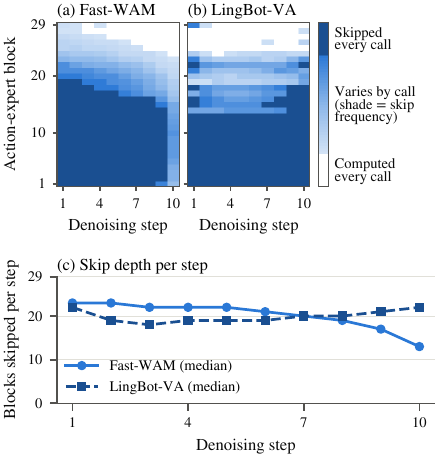}
    \caption{Where FGA skips: gate decisions in one LIBERO-Long episode.
    \textbf{(a, b)} Skipped cells (action denoising step, action-expert block) of Fast-WAM and LingBot-VA
    \textbf{(c)} The number of gated blocks skipped at each denoising step, as the median over calls.
    }
    \label{fig:skip_analysis}
\end{figure}

\begin{figure*}[t]
    \centering
    \includegraphics[width=\textwidth]{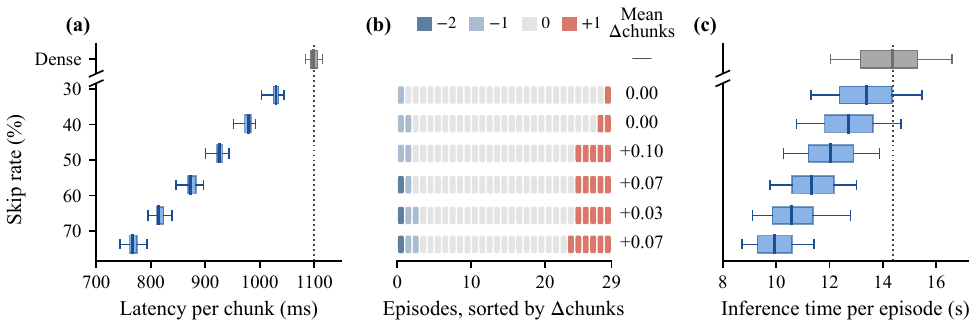}
    \caption{Inference cost of closed-loop episodes at different skip rates for Fast-WAM, LIBERO-Object on one NVIDIA TITAN RTX . Each FGA row is placed at its skip rate.
    \textbf{(a)} Latency per chunk of each episode. 
    \textbf{(b)} Change in the number of chunks against the Dense episode on the same task and initial state. Each square is one episode.
    \textbf{(c)} Inference time per episode. 
    }
    \label{fig:episode_cost}
\end{figure*}

\paragraph{Generalization to RoboTwin 2.0.}\
\cref{tab:robotwin} extends the evaluation to bimanual manipulation and domain-randomized scenes.
On both LingBot-VA and Fast-WAM, FGA remains close to dense inference. On Fast-WAM, it balances the two fixed C\(^3\)ache configurations, outperforming the more aggressive configuration while skipping more cells than the conservative one.
FGA also retains most of the dense performance on HY-VLA, which shows preliminary evidence that FGA extends beyond WAMs.

\subsection{Analysis}
\label{sec:analysis}

\paragraph{Policy- and call-dependent allocation.}\
\cref{fig:skip_analysis} visualizes FGA's skip patterns over one LIBERO-Long episode for Fast-WAM and LingBot-VA.
Although both policies allocate more computation to deeper action blocks, neither follows a fixed depth schedule.
Fast-WAM computes progressively more blocks as denoising proceeds, whereas LingBot-VA skips most aggressively at the first and last steps.
Thus, FGA adapts its allocation across policies and calls rather than imposing a fixed cached range.

\begin{table}[t]
  \caption{\textbf{Inference cost of closed-loop episodes.} LingBot-VA on LIBERO-Object.
  \textit{Changed} counts episodes that changes number of chunks.
  \textit{Faster} counts episodes faster than Dense.
  C$^3$ache uses the [4,9], $\tau{=}0$ configuration of \cref{tab:liberopro}.
  }
  \label{tab:episode_cmp}
  \centering\small
  \setlength{\tabcolsep}{3pt}
  \begin{tabular}{@{}lccccc@{}}
    \toprule
    Method & $\Delta$Chunks & Changed & Skip (\%) & Median (s) & Faster \\
    \midrule
    Dense         & --        & --    & --   & 64.9 & -- \\
    \midrule
    C$^3$ache     & $+1.77$   & 25/30 & 54.6 & 60.1 & 25/30 \\
    FGA           & $+0.17$   & 6/30  & 53.7 & 58.6 & 29/30 \\
    \bottomrule
  \end{tabular}
\end{table}

\paragraph{Closed-loop episode-level savings.}
\cref{tab:episode_cmp,fig:episode_cost} show that FGA translates per-call acceleration into episode-level savings while leaving the number of replanning calls largely unchanged.
On LingBot-VA, FGA changes number of chunks for far less episodes with a mean increase of 0.17 chunks, compared to 1.77 chunks for C$^3$ache.
The same behavior holds across Fast-WAM skip rates, where the mean change remains between at most 0.10 chunks as the skip rate increases.
Consequently, FGA reduces the median episode inference time from 64.9 s to 58.6 s on LingBot-VA and achieves a 1.45$\times$ chunk-level speedup on Fast-WAM.
Together, these results show that FGA preserves the closed-loop rollout length while converting per-call acceleration into consistent episode-level savings.

\begin{figure}[t]
    \centering
    \includegraphics[width=\linewidth]{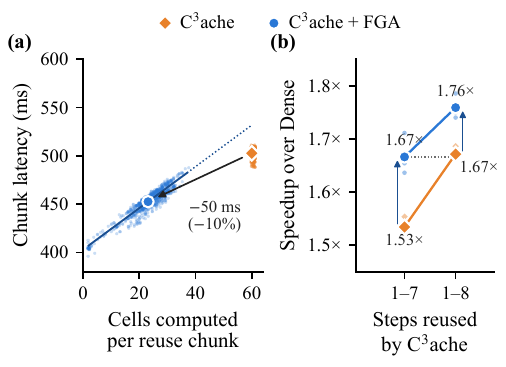}
    \caption{FGA used with C$^3$ache for Fast-WAM on LIBERO.
    \textbf{(a)} Reuse chunk latency against the number of computed cells. Large markers are means.
    \textbf{(b)} Speedup in mean latency per chunk, averaged over four GPUs; small points are individual GPUs.
    }
    \label{fig:c3fga_stack}
\end{figure}

\paragraph{Complementary savings with step skipping.}
In \cref{fig:c3fga_stack}, we show that FGA can complement C$^3$ache by gating action action blocks of denoising steps that it does not reuse.
FGA improves the mean per-chunk speedup when steps 1–7 are reused, and the speedup further increases when steps 1–8 are reused.
The gains remain consistent across the evaluated GPUs, showing that FGA complements step skipping methods by reducing computation within the denoising steps. 



\section{Conclusion}
\label{sec:conclusion}

We propose Flexible Grounded Acceleration (FGA), which exploits block-level redundancy across inference chunks in WAMs with separate action experts. 
FGA uses a lightweight cross-modal attention fingerprint to identify redundant block updates and predicts their residuals from cached computations. 
Its skip decisions vary across policies, denoising steps, and inference calls, while a deployment-time controller allows a single checkpoint to support different compute budgets. 
Across four AR and non-AR WAMs, FGA skips action-expert cells on LIBERO while remaining within 1.6 percentage points of dense inference. It also remains effective under distribution shift and on RoboTwin 2.0, produces episode-level latency savings without lengthening rollouts, and can be combined with denoising-step reuse for further acceleration.


\newpage

{
    \small
    \bibliographystyle{ieeenat_fullname}
    \bibliography{main}
}

\clearpage
\setcounter{page}{1}
\maketitlesupplementary
\appendix

\setcounter{figure}{0}
\setcounter{table}{0}
\renewcommand{\theHfigure}{S\arabic{figure}}
\renewcommand{\theHtable}{S\arabic{table}}

\addtocontents{toc}{\protect\setcounter{tocdepth}{2}}
\tableofcontents


\section{Further motivation analyses}
\label{sec:supp_motivation}

\Cref{sec:motivation} motivates the grounded fingerprint of FGA with two observations.
First, an action block depends on its visual context $V_c$ as well as on its input, so the fingerprint should capture both.
In particular, of the several parts that make up $V_c$ in LingBot-VA, the action blocks depend most on the predicted video $P_c$, so its fingerprint takes its context tokens from $P_c$.
Second, when neither the block input nor $V_c$ has changed much since an earlier chunk, the block re-derives an update it has already computed; this is the redundancy that FGA skips.
This section examines each observation in more detail.

\subsection{Context and input swap}
\label{sec:supp_ctx_swap}

\begin{figure}[t]
    \centering
    \includegraphics[width=\linewidth]{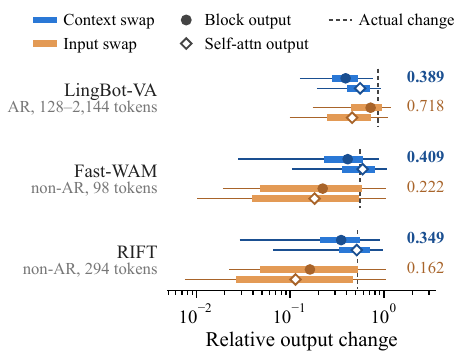}
    \caption{Change of the action blocks' outputs when only the visual context $V_c$ or only the block input is taken from the previous call on LIBERO-10.
    Numbers are the $\Delta_{\mathrm{res}}$ medians. 
    }
    \label{fig:ctx_swap_pooled}
\end{figure}

\Cref{sec:motivation} shows how the relative sensitivity of block outputs to visual context and input varies across action blocks. 
Here, we describe the measurement protocol and present the aggregated results across all blocks.
To separate the two inputs of an action block, we re-run every cell $(c,t,b)$ twice: 
the \emph{context swap} keeps the block input of call $c$ and replaces $V_c$ with $V_{c-1}$, 
and the \emph{input swap} keeps $V_c$ and feeds the block input of call $c-1$.
The rollout always continues from the unmodified block output, so each swap affects only the probed block.

We run 50 episodes per model on LIBERO-10 (five per task) without skipping and probe all 300 cells (10 denoising steps $\times$ 30 blocks) of every call, giving 243k cells for LingBot-VA, 374k for Fast-WAM and 380k for RIFT.
In Fast-WAM, $V_c$ is the 98-token video prefill of the current frame, and in RIFT it holds 98 observation and 196 anticipation tokens.
In LingBot-VA, it is everything the action tokens attend to besides themselves: the video history, the current observation, the predicted video and the committed past actions, 128--2{,}144 tokens over an episode, together with their position encodings.

\Cref{fig:ctx_swap_pooled} pools all cells of each model.
In all three models, the context swap changes the block residual considerably, but it is not the only driver, as the block input matters as well. 
In Fast-WAM and RIFT, the context swap has a greater effect on the block output than the input swap across all episodes, whereas the input swap has a greater impact in LingBot-VA.
At the self-attention output, where the action tokens attend to $V_c$, the context swap has the larger effect in all three models and in every episode.

\begin{figure}[t]
    \centering
    \includegraphics[width=0.85\linewidth]{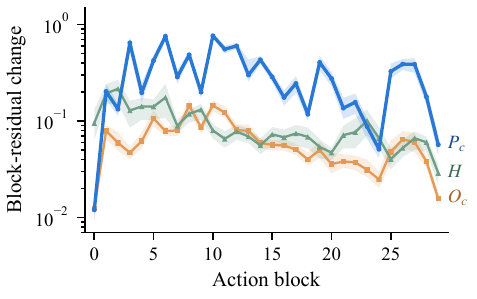}
    \caption{Median $\Delta_{\mathrm{res}}$ per action block when one part of the video KV of LingBot-VA is removed, with the 25th--75th percentiles shaded. Each line is labeled with the removed part: the current predicted video $P_c$, the current observation $O_c$ or the history $H$.}
    \label{fig:video_kv_split_blocks}
\end{figure}

The context swap in \Cref{fig:ctx_swap_pooled} replaces $V_c$ as a whole. In LingBot-VA, $V_c$ combines the history $H$, the current observation $O_c$ and the predicted video $P_c$, so we further ask which of these parts the action blocks depend on.
\Cref{fig:video_kv_split_blocks} breaks the video-KV removal experiment of \cref{sec:motivation} down by action block: the block input is kept fixed, one part of the video KV is removed, and the block output is recomputed.
Removing $P_c$ gives the largest median change in 26 of the 30 blocks, which shows that dependence on the predicted video holds across most action blocks.


\subsection{Redundancy in reasoning}
\label{sec:supp_redundancy}

\begin{figure}[t]
    \centering
    \includegraphics[width=\linewidth]{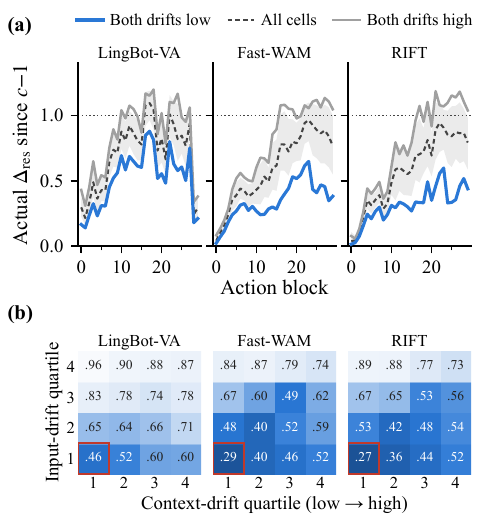}
    \caption{
    Dense rollouts on LIBERO-10. $\Delta_{\mathrm{res}}$ is the relative error of reusing a block's residual from call $c-1$.
    \textbf{(a)} Median $\Delta_{\mathrm{res}}$ per action block (shading: IQR) for all cells and for cells whose drifts both fall in the lowest or highest quartile. Dotted line: error of dropping the block.
    \textbf{(b)} Median $\Delta_{\mathrm{res}}$ for each pair of input- and context-drift quartiles; red boxes mark the cells where both drifts are lowest.
    }
    \label{fig:supp_redundancy}
\end{figure}

Dense inference evaluates the same cells $(t,b)$ in every call.
We ask whether these evaluations produce genuinely new updates or largely reconstruct residuals that the preceding call has already computed.
We probe dense rollouts of the released LingBot-VA, Fast-WAM and RIFT checkpoints on LIBERO-10, five episodes per task.
For every cell $(c,t,b)$ with $c \ge 1$, we measure
\[
\Delta_{\mathrm{res}} = \frac{\|r_{c,t,b}-r_{c-1,t,b}\|}{\|r_{c,t,b}\|}.
\]
This quantity is the relative error incurred by reusing the residual from call $c-1$. 
In comparison, dropping the block altogether has relative error 1.
Thus, $\Delta_{\mathrm{res}} < 1$ indicates computation that could be reused rather than recomputed.
Redundancy is pronounced in the shallower blocks (\cref{fig:supp_redundancy}(a)), and this depth profile agrees with where FGA performs most of its skipping (\cref{sec:analysis}).

The repeated updates are not arbitrary: they can be located from changes in the two inputs of the block.
We relate $\Delta_{\mathrm{res}}$ to the input drift $\|x_{c,t,b}-x_{c-1,t,b}\|/\|x_{c,t,b}\|$ and the context drift $\|V_c-V_{c-1}\|/\|V_c\|$.
Context drift is measured on the attention values of aligned context tokens at block $b$: the 98 prefill tokens of Fast-WAM, the 294 observation and anticipation tokens of RIFT, and the predicted-video tokens of LingBot-VA.
Both drifts are divided into quartiles within each $(\mathrm{episode},t,b)$, so each comparison is between calls corresponding to the same cell.
Cells in which both inputs change little exhibit strong redundancy (\cref{fig:supp_redundancy}(b)).
In every block of every model, the median reuse error of these low-drift cells is below that of the full population (\cref{fig:supp_redundancy}(a)).


These results establish two points: dense calls largely reconstruct many of the residual updates already produced by the preceding call, particularly in shallow blocks, and input and context stability provide observable signals for locating this reusable computation.

\section{Algorithms}
\label{sec:supp_algorithms}

\Cref{alg:skip_eval,alg:skip_train} give the skip evaluation of \cref{sec:skip_eval} and the skip-robust fine-tuning of \cref{sec:skip_train} as pseudocode.

\subsection{Grounded skip evaluation}
\label{sec:supp_alg_eval}

\begin{algorithm}[t]
  \caption{Skip evaluation for one inference call $c$.}
  \label{alg:skip_eval}
  \small
  \begin{algorithmic}[1]
    \Require visual context $V_c$; caches $\mathcal{C}_{t,b}$ and score averages $m_{t,b}$ from earlier calls; controller bias $\omega$
    \State $n_{\mathrm{cand}} \gets 0$, \ $n_{\mathrm{skip}} \gets 0$
    \For{$t = 1, \dots, T$} \Comment{action denoising steps}
      \State $x \gets$ action tokens entering block $0$ at step $t$
      \For{$b = 0, \dots, L-1$}
        \If{$b = 0$}
          \State $y \gets B_0(x;\, V_c, t)$ \Comment{first block: always run}
        \Else
          \State $x_{\mathrm{fp}} \gets$ fingerprint of $x$ and $V_c$ \Comment{Eq.~\eqref{eq:fingerprint}}
          \State $\mathit{skip} \gets \textbf{false}$
          \If{$\mathcal{C}_{t,b}$ is not empty}
            \State $s \gets$ score of $x_{\mathrm{fp}}$ against $x_{\mathrm{fp}}^{(j)}$ \Comment{Eq.~\eqref{eq:gate_score}}
            \State $\tau \gets \max(\tau_{\mathrm{floor}},\, m_{t,b} - \delta) + \omega$ \Comment{Eq.~\eqref{eq:gate_threshold}}
            \State $m_{t,b} \gets \alpha s + (1-\alpha)\, m_{t,b}$
            \If{$\mathcal{C}_{t,b}$ holds two computations}
              \State $n_{\mathrm{cand}} \gets n_{\mathrm{cand}} + 1$, \ $\mathit{skip} \gets (s \ge \tau)$
            \EndIf
          \EndIf
          \If{$\mathit{skip}$}
            \State $y \gets x_{\mathrm{fp}} + \hat{r}$ \Comment{Eqs.~\eqref{eq:secant}, \eqref{eq:secant_beta}}
            \State $n_{\mathrm{skip}} \gets n_{\mathrm{skip}} + 1$
          \Else
            \State $y \gets B_b(x;\, V_c, t)$
            \State add $(x_{\mathrm{fp}},\, y - x_{\mathrm{fp}})$ to $\mathcal{C}_{t,b}$, evicting the oldest entry
          \EndIf
        \EndIf
        \State $x \gets y$
      \EndFor
      \State update the noisy action chunk with the velocity predicted from $x$
    \EndFor
    \State $\rho_c \gets n_{\mathrm{skip}} / n_{\mathrm{cand}}$ \Comment{if $n_{\mathrm{cand}} > 0$}
    \State $\omega \gets \operatorname{clip}\big(\omega + \eta_\omega(\rho_c - \rho^\star),\, -\Omega,\, \Omega\big)$ \Comment{Eq.~\eqref{eq:controller}}
    \State \Return the denoised action chunk
  \end{algorithmic}
\end{algorithm}

\Cref{alg:skip_eval} runs once per inference call.
Each cell $(t,b)$ keeps a cache $\mathcal{C}_{t,b}$ with the fingerprints and residuals of its last two computations, together with the moving average $m_{t,b}$ of its gate scores ($\text{EMA}_s$ in \cref{eq:gate_threshold}), which starts at the cell's first score.
The caches persist across the calls of an episode and are cleared when a new episode starts.
A cell can be skipped only if it lies after the first block and its cache holds two computations with distinct fingerprints, so that the secant of \cref{eq:secant_beta} is defined; we call such a cell a \emph{candidate}.
The first two calls of an episode have no candidates and therefore run densely.
When a policy batches several classifier-free guidance branches, the score of \cref{eq:gate_score} is the minimum over the branches, and $\beta$ is computed for each branch.
The controller steers the share of candidates that are skipped, whereas every skip rate reported in the paper is the fraction of all cells (10 steps $\times$ 30 blocks per call, including block 0 and the first two calls of each episode).
For LingBot-VA, the pass that commits the executed chunk to the KV cache always runs densely and is not gated.

\subsection{Skip-robust fine-tuning}
\label{sec:supp_alg_train}

\begin{algorithm}[t]
  \caption{Skip-robust fine-tuning: one optimizer step.}
  \label{alg:skip_train}
  \small
  \begin{algorithmic}[1]
    \Require self-attention weights and secant gains $(g_0, g_1)$ (trained); frozen dense teacher; multiplier $\lambda$
    \For{$k = 1, \dots, K$} \Comment{micro-batches}
      \State sample $n$ consecutive chunks of one demonstration episode, spaced by the replanning interval
      \State sample one step $t \sim \mathcal{U}\{1, \dots, T\}$ and one noise sample for all $n$ chunks
      \State set the targets of $\mathcal{L}_{\mathrm{dist}}$ to the teacher's dense predictions
      \If{$u < 0.5$, \ $u \sim \mathcal{U}(0,1)$} \Comment{skip micro-batch}
        \For{$b = 0, \dots, L-1$}
          \State $y_i \gets B_b(x_i;\, V_i, t)$ for every chunk $i$ \Comment{one batched pass}
          \For{$i = 1, \dots, n$} \Comment{in rollout order}
            \If{$b \ge 1$ and cell $(i, b)$ is a candidate}
              \State $s_i, \tau_i$ against the last computed chunks before $i$
              \State $h_i \gets \mathbb{1}[s_i \ge \tau_i]$, \ $p_i \gets \sigma\big((s_i - \tau_i)/\kappa\big)$
              \State $y_i \gets y_i + \big(h_i + p_i - \operatorname{sg}(p_i)\big)\,(\hat{y}_i - y_i)$
            \EndIf
          \EndFor
          \State $x_i \gets y_i$ for every chunk $i$
        \EndFor
        \State $\tilde{\rho} \gets$ mean of $p$ over all candidates; \ $\tilde{\rho}_i \gets$ mean over those of chunk $i$
        \State $\mathcal{L} \gets \mathcal{L}_{\mathrm{dist}} + \lambda(\rho^\star - \tilde{\rho}) + \mu \operatorname{Var}_i(\tilde{\rho}_i)$ \Comment{Eq.~\eqref{eq:objective}}
        \State $\lambda \gets \max\big(0,\, \lambda + \eta_\lambda(\rho^\star - \tilde{\rho})\big)$ \Comment{Eq.~\eqref{eq:dual_ascent}}
      \Else
        \State dense forward pass; \ $\mathcal{L} \gets \mathcal{L}_{\mathrm{dist}}$
      \EndIf
      \State accumulate $\nabla \mathcal{L}$
    \EndFor
    \State AdamW step on the self-attention weights and on the gains
  \end{algorithmic}
\end{algorithm}

\Cref{alg:skip_train} shows one optimizer step.
Within a skip micro-batch, all $n$ chunks pass through each block together, and the gate then visits the chunks in rollout order.
A chunk is compared with the last chunks before it that computed the cell, exactly as at inference: the score, the moving-average threshold and the candidate condition follow \cref{alg:skip_eval}, with the controller bias fixed at $\omega = 0$.
The straight-through mix keeps the hard decision $h_i$ in the forward pass and gives $p_i$ the gradient of \cref{eq:st_grad}; the prediction $\hat{y}_i = x_{\mathrm{fp}} + \hat{r}$ treats the cached residuals as constants, while the current fingerprint and the gains receive gradients.
The output of a skipped cell, rather than its dense output, enters the next block, so skip errors propagate through the network as they do at inference.

\section{Implementation details}
\label{sec:supp_impl}

\subsection{Hyperparameters}
\label{sec:supp_hparams}

\begin{table}[t]
  \caption{\textbf{FGA hyperparameters}
  }
  \label{tab:supp_hparams}
  \centering
  \footnotesize
  \setlength{\tabcolsep}{4pt}
  \begin{tabular}{@{}lll@{}}
    \toprule
    & Hyperparameter & Value \\
    \midrule
    \multicolumn{3}{@{}l}{\textit{Inference (\cref{sec:skip_eval})}} \\
    $M$ & context tokens in the fingerprint & 32 \\
    $\alpha$ & moving-average rate of the score & 0.3 \\
    $\delta$ & margin below the moving average & 0.2 \\
    $\tau_{\mathrm{floor}}$ & absolute floor & calibrated, \cref{sec:supp_hparams} \\
    $\beta_{\max}$ & clip of the secant coefficient & 4 \\
    $\eta_\omega$ & controller step size & 0.05 \\
    $\Omega$ & controller bias limit & 0.3 \\
    -- & blocks that always run & first block \\
    -- & denoising steps that always run & last (RoboTwin only) \\
    \midrule
    \multicolumn{3}{@{}l}{\textit{Fine-tuning (\cref{sec:skip_train})}} \\
    $n$ & chunks per micro-batch & 8 / $\le$16 / episode \\
    -- & probability of a skip micro-batch & 0.5 \\
    $\kappa$ & gate temperature & 0.05 (HY-VLA: 0.01) \\
    $\rho^\star$ & target soft skip rate (candidates) & 0.7 \\
    $\eta_\lambda$ & multiplier step per skip micro-batch & $0.05\cdot 10/A$ \\
    $\mu$ & weight of the balance term & 0.3 \\
    -- & trained parameters & self-attention, gains \\
    -- & optimizer & AdamW \\
    -- & learning rate, self-attention / gains & $10^{-5}$ / $10^{-3}$ \\
    $K$ & micro-batches per optimizer step & 80 \\
    -- & optimizer steps & 1{,}000 \\
    \bottomrule
  \end{tabular}
\end{table}

\Cref{tab:supp_hparams} lists the hyperparameters of FGA.
The fingerprint draws its $M$ context tokens from the predicted video for LingBot-VA, from the current observation for Fast-WAM and PFD, and from the learned anticipation tokens for RIFT (\cref{sec:skip_eval}).

For fine-tuning, a micro-batch holds $n$ consecutive chunks of one demonstration episode: 8 for Fast-WAM and PFD, up to 16 for RIFT and HY-VLA, and the whole episode for LingBot-VA.
The trained self-attention layers are those of every block in LingBot-VA; in the mixture-of-transformers models, those of both experts in Fast-WAM and PFD; in HY-VLA, only the $q$, $k$, $v$ and $o$ projections of the action expert's self-attention are trained.
The multiplier $\lambda$ is updated on every skip micro-batch (\cref{eq:dual_ascent}) with step size $\eta_\lambda = 0.05 \cdot 10/A$, where $A$ is the number of micro-batches per GPU per optimizer step, so that $\lambda$ moves as much per optimizer step as in an 8-GPU run with $A = 10$.


\subsection{Fine-tuning cost}
\label{sec:supp_ft_cost}

\begin{table}[t]
  \caption{\textbf{Fine-tuning cost} of FGA against the reported cost of step distillation on the same base policies. 
  }
  \label{tab:supp_ft_cost}
  \centering
  \footnotesize
  \setlength{\tabcolsep}{3pt}
  \begin{tabular}{@{}llrlrr@{}}
    \toprule
    Method & Trained & Steps & GPUs & Time (h) & GPU-h \\
    \midrule
    \multicolumn{6}{@{}l}{\textit{LIBERO}} \\
    Flash-WAM~\cite{akbari2026flash} & all & 2{,}000 & 4$\times$H100 & 24 & 384 \\
    FGA (LingBot-VA) & self-attn & 1{,}000 & 2--4$\times$H200 & 5.2--9.7 & 88 \\
    FGA (Fast-WAM) & self-attn & 1{,}000 & 2$\times$H200 & 29.3 & 59 \\
    FGA (PFD) & self-attn & 1{,}000 & 2$\times$H200 & 38.8 & 78 \\
    FGA (RIFT) & self-attn & 1{,}000 & 2$\times$H200 & 42.1 & 84 \\
    \midrule
    \multicolumn{6}{@{}l}{\textit{RoboTwin~2.0}} \\
    RealtimeWAM~\cite{lv2026realtimewam} & LoRA & 30{,}000 & 16$\times$H100 & 8.1 & 129 \\
    FGA (Fast-WAM) & self-attn & 1{,}000 & 4$\times$H200 & 7.9 & 31 \\
    FGA (LingBot-VA) & self-attn & 1{,}000 & 4$\times$H200 & 4.1 & 16 \\
    FGA (HY-VLA) & self-attn & 1{,}000 & 4$\times$H200 & 5.3 & 21 \\
    \bottomrule
  \end{tabular}
\end{table}

In this section, we explore the fine-tuning cost of FGA-WAM and compare it with that of existing step-distillation baselines.
Fine-tuning for FGA-WAM runs for only 1{,}000 optimizer steps of 80 micro-batches each (\cref{sec:supp_hparams}), updates only the self-attention layers and the secant gains while all other weights stay frozen.
LingBot-VA is fine-tuned separately for each LIBERO suite from a per-suite checkpoint, whereas Fast-WAM, PFD and RIFT are each fine-tuned once on all four suites, matching how their released checkpoints were trained.

\Cref{tab:supp_ft_cost} sets these costs against those reported for step distillation: FGA needs fewer optimizer steps and fewer GPU-hours than both Flash-WAM on LingBot-VA and RealtimeWAM on Fast-WAM.
For LingBot-VA on LIBERO, steps and time are per suite and GPU-hours are summed over the four suites.
RealtimeWAM reports its training time for the settings of its RoboTwin ablation, whose full method is built on Fast-WAM, so we list it under RoboTwin~2.0.
We use H200 GPUs only because our cluster provides them, however FGA does not rely on their 141\,GB of memory: its measured training peaks on LIBERO are 28--42\,GiB per GPU, well within the 80\,GB of the H100 GPUs used by the baselines.

\section{Ablations}
\label{sec:supp_ablation}

\subsection{Ablation of FGA's components}
\label{sec:supp_xcache}

\begin{table}[t]
  \caption{\textbf{Ablation of FGA's components} on LIBERO, one seed with 500 trials per suite.}
  \label{tab:supp_xcache}
  \centering
  \footnotesize
  \setlength{\tabcolsep}{3.5pt}
  \begin{tabular}{@{}lcccccc@{}}
    \toprule
    & \multicolumn{5}{c}{SR (\%)} & Skip \\
    \cmidrule(lr){2-6}
    Setting & Spatial & Object & Goal & Long & Avg. & (\%) \\
    \midrule
    \multicolumn{7}{@{}l}{\textit{LingBot-VA (AR), seed 0}} \\
    Dense & 96.4 & 99.2 & 97.4 & 96.4 & 97.35 & -- \\
    FGA & 96.8 & 98.4 & 94.0 & 95.0 & 96.05 & 51.5 \\
    $-$\,secant & 95.8 & 98.8 & 93.4 & 80.8 & 92.20 & 51.6 \\
    $-$\,secant, $-$\,grounding & 91.0 & 98.0 & 91.6 & 60.6 & 85.30 & 54.6 \\
    \midrule
    \multicolumn{7}{@{}l}{\textit{Fast-WAM (non-AR), seed 42}} \\
    Dense & 98.0 & 99.0 & 97.0 & 95.0 & 97.25 & -- \\
    FGA & 97.0 & 99.2 & 96.6 & 92.6 & 96.35 & 58.7 \\
    $-$\,secant & 96.8 & 99.2 & 96.6 & 92.6 & 96.30 & 58.5 \\
    $-$\,secant, $-$\,grounding & 65.6 & 76.8 & 66.2 & 38.8 & 61.85 & 62.8 \\
    \bottomrule
  \end{tabular}
\end{table}
Methodologically, X-Cache~\cite{zeng2026x} is close to FGA: it also caches block residuals and skips blocks across chunks.
However, it targets a different phase: X-Cache accelerates the video phase of few-step AR driving world models, whereas FGA, like C$^3$ache~\cite{zhao2026c}, accelerates the action phase of WAMs.
The main text therefore compares FGA with C$^3$ache, and we compare it with X-Cache here by porting X-Cache's gate and residual reuse to the action expert.
The two methods share a common gating scaffold, but they differ in what the gate measures, and what a skipped cell outputs.
\textbf{(i)}~X-Cache fingerprints a block by its input alone, subsampled to 32 tokens, whereas FGA's fingerprint also captures the attention of the action tokens to $M = 32$ tokens of $V_c$ (\cref{eq:fingerprint}).
\textbf{(ii)}~A skipped cell in X-Cache reuses its cached residual, whereas FGA extrapolates it with the secant predictor (\cref{eq:secant}).
\textbf{(iii)}~FGA's skip-rate controller (\cref{eq:controller}) has no counterpart in X-Cache.

\Cref{tab:supp_xcache} removes the grounded fingerprint and the secant predictor in turn on the AR LingBot-VA and the non-AR Fast-WAM.
In \emph{$-$\,secant}, a skipped cell reuses its last cached residual, $\hat{r} = r^{(j)}$, instead of extrapolating it.
\emph{$-$\,grounding} further drops the attention to $V_c$ from the gate's fingerprint, so that the gate sees only the block input; the policy itself still attends to $V_c$.
The last row of each policy thus pairs an input-only fingerprint with residual reuse, as in X-Cache.
All rows except Dense are fine-tuned with their own gate in the loop (\cref{sec:skip_train}), with the same skip target and the same number of fine-tuning steps.

Removing the secant predictor hurts LingBot-VA, mainly on the long-horizon tasks of LIBERO-Long.
This is consistent with LingBot-VA's residual changing much more between chunks(\cref{fig:c3_cos_sim}). When the residual drifts, extrapolating it is more accurate than reusing it.
Removing the grounding as well hurts both policies further, and Fast-WAM far more than LingBot-VA.
In Fast-WAM, the block output depends more on $V_c$ than on the block input (\cref{fig:ctx_swap_pooled}), so a gate that sees only the block input misses much of what drives the block.
As a result, the X-Cache-style configuration falls well below Dense in both policies, whereas FGA stays close to it.

\subsection{Chunk balance}
\label{sec:supp_balance}


\begin{figure}[t]
  \centering
  \includegraphics[width=\linewidth]{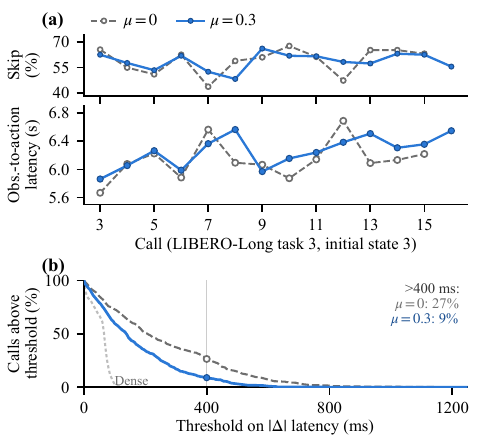}
  \caption{\textbf{Replanning latency without ($\mu = 0$, dashed) and with ($\mu = 0.3$) the balance term.} 
  \textbf{(a)}~Skip rate and observation-to-action latency of each call in one episode.
  \textbf{(b)}~Share of call-to-call latency changes above a threshold, over 29 episodes per checkpoint, with dense for reference. 
  }
  \label{fig:supp_balance_latency}
\end{figure}

\begin{table}[t]
  \caption{\textbf{Effect of the chunk-balance term} on LingBot-VA, LIBERO-Long. Fine-tuning without ($\mu = 0$) and with ($\mu = 0.3$) the balance term of \cref{eq:balance}.}
  \label{tab:supp_balance}
  \centering
  \footnotesize
  \setlength{\tabcolsep}{3.5pt}
  \begin{tabular}{@{}ccccccc@{}}
    \toprule
    & SR & Skip & \multicolumn{4}{c}{Per-call skip rate within an episode} \\
    \cmidrule(l){4-7}
    $\mu$ & (\%) & (\%) & Std (pp) & Range (pp) & Min (\%) & $< -10$\,pp (\%) \\
    \midrule
    0 & 94.4 & 54.7 & 6.2 & 21.4 & 48.0 & 9.4 \\
    0.3 & 95.0 & 54.8 & 4.4 & 16.1 & 51.2 & 3.6 \\
    \bottomrule
  \end{tabular}
\end{table}

The skip-rate constraint (\cref{eq:rate_loss}) fixes only the aggregated rate.
Without the balance term (\cref{eq:balance}), the model can meet it by skipping almost every block in some chunks and few in others.
Uneven skipping makes the latency of individual calls uneven, so that a fixed replanning deadline is harder to meet, and it can concentrate the errors of skipped blocks in a few calls of a rollout.
To measure both effects, we fine-tune LingBot-VA on LIBERO-Long with $\mu = 0$ and $\mu = 0.3$, otherwise identically, and evaluate both checkpoints at the same controller target on the same 500 episodes.
We use LIBERO-Long because its episodes have the most calls, and we run one fine-tuning run per arm.
\Cref{tab:supp_balance} reports the success rate, the realized skip rate and the spread of the per-call skip rate, and \cref{fig:supp_balance_latency} shows how the skips are distributed over the calls of an episode.

Without the balance term, the skip rate varies noticeably from one call to the next, whereas with the term, the calls of an episode skip far more uniformly, and the spread shrinks in nearly every episode.
Most of the gain comes from starved calls, which skip much less than the rest of their episode.
Evening out the skips does not hurt the policy, as the success rate is statistically unchanged. 
With $\mu = 0.3$ the replanning latency is also steadier (\cref{fig:supp_balance_latency}), which we measure on timed LIBERO-Long episodes per checkpoint.

\section{Additional results and analysis}
\label{sec:supp_results}

\subsection{Why C\texorpdfstring{$^3$}{3}ache does not transfer to LingBot-VA}
\label{sec:supp_c3ache}

\begin{figure}[t]
    \centering
    \includegraphics[width=0.9\linewidth]{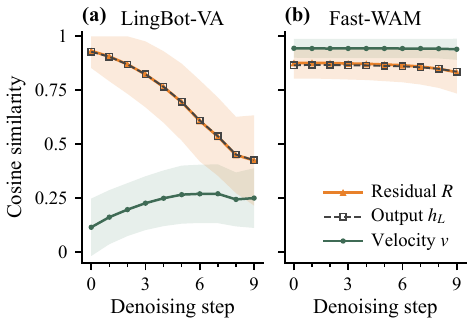}
    \caption{Cosine similarity between consecutive chunks of an episode at the same denoising step, for \textbf{(a)} LingBot-VA and \textbf{(b)} Fast-WAM. }
    \label{fig:c3_cos_sim}
\end{figure}

C$^3$ache~\cite{zhao2026c} reuses the residual of the whole action-expert stack, $R$, from an earlier chunk at the same denoising step, which assumes that $R$ changes little from one chunk to the next.
\Cref{fig:c3_cos_sim} tests this assumption on both policies.
In Fast-WAM, it holds throughout denoising, where consecutive chunks have closely aligned residuals at every step, with little variation across chunk pairs, and nearly identical predicted velocities.
In LingBot-VA, the assumption weakens as denoising proceeds, as the similarity falls with every step and varies more and more across chunk pairs.
The predicted velocity is even less stable, with low similarity between consecutive chunks at every step.

This is consistent with LingBot-VA conditioning each chunk on newly predicted video (\cref{sec:motivation}), and with the main LIBERO results (\cref{sec:main_results}).
Because its cached step range and refresh interval are fixed in advance, C$^3$ache cannot tell the chunk pairs whose residual stays similar from those whose residual has changed, whereas FGA decides for every cell of every chunk whether to skip, from a fingerprint that tracks both the block input and the predicted video (\cref{sec:skip_eval}).

\subsection{Choice of C\texorpdfstring{$^3$}{3}ache's cached range and refresh interval}
\label{sec:supp_c3_sweep}

\begin{figure}[t]
    \centering
    \includegraphics[width=0.9\linewidth]{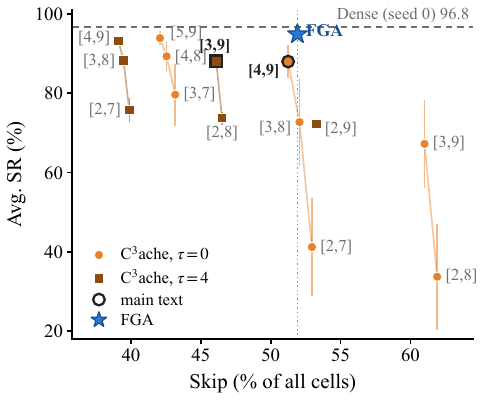}
    \caption{\textbf{C$^3$ache's cached range and refresh interval on LingBot-VA.}
    Average LIBERO success rate against skip rate for 14 C$^3$ache configurations, labeled with their cached steps $[a,b]$.
    }
    \label{fig:supp_c3_sweep}
\end{figure}

C$^3$ache has two hyperparameters: the range $[a,b]$ of denoising steps whose residual it reuses, and the refresh interval $\tau$, where the cache is recomputed every $\tau$ chunks.
On LingBot-VA, the main text uses $[4,9]$ with $\tau = 0$ and $[3,9]$ with $\tau = 4$ (\cref{sec:main_results}).
To test whether these settings are unusually weak, we evaluate 12 further configurations with $a \in \{2,\dots,5\}$, $b \in \{7,8,9\}$ and $\tau \in \{0,4\}$, keeping those that skip at least about 40\% of all cells.
Ranges that start at step 0 or 1 are left out, after a separate run of $[0,7]$ with $\tau = 0$ reached only 0.4\% average success.
All configurations are evaluated on the same episodes: the first 10 initial states of each task in the four LIBERO suites under three seeds, 1{,}200 episodes per configuration.
\Cref{fig:supp_c3_sweep} shows that among the eight configurations that skip at least 46\% of all cells, the two used in the main text have the highest success rate.
Every configuration that skips more than FGA falls 22--61\,pp below it.
No evaluated C$^3$ache configuration attains both FGA's success rate and its skip rate.

\begin{figure*}[t]
  \centering
  \includegraphics[width=\textwidth]{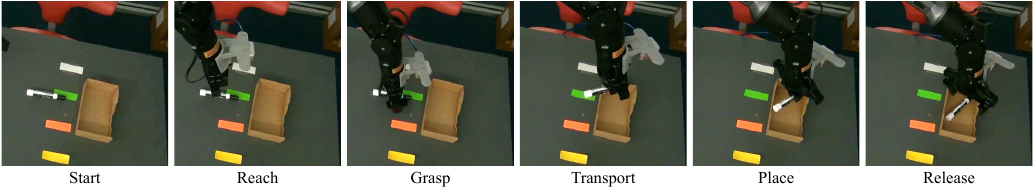}
  \caption{\textbf{Real-world rollout with FGA.} Frames of one trial of $\pi_{0.5}$ + FGA on the pen-in-box task, in temporal order, from the fixed scene camera: the arm reaches for the pen, grasps it, carries it into the box and releases it. Brightness is scaled by the same factor in all frames for display.}
  \label{fig:supp_real_rollout}
\end{figure*}

\subsection{Overhead of the skip gate}
\label{sec:supp_overhead}

\Cref{tab:supp_overhead} reports the overhead of computing the fingerprint and the gate
scores, measured on the same runs as the episode-level timing analysis in \cref{sec:analysis}.

\paragraph{Compute.}
All measurements use LIBERO-Object with 30 episodes per setting.
Latencies are means per call on one NVIDIA TITAN RTX, with the Fast-WAM family
running on CUDA graphs and LingBot-VA in eager mode.
We count FLOPs with \texttt{torch.utils.flop\_counter} and add the element-wise
operations of the gate, such as its cosine similarities and the secant.
On the Fast-WAM family a skipped cell costs 0.24 of a block, and a computed cell
costs 5--7\% more than the dense block, and on LingBot-VA, a skipped cell costs only 0.05 of a block.
FGA cuts action-phase FLOPs by $1.66$--$1.73\times$ on the Fast-WAM family and by $1.90\times$ on LingBot-VA.

\begin{table}[t]
  \caption{\textbf{Cost of FGA's gate.} Cost of a computed and of a skipped gated cell, in units of one action block (FLOPs), and the action phase of one call with FGA against dense inference.
  }
  \label{tab:supp_overhead}
  \centering
  \footnotesize
  \setlength{\tabcolsep}{2.5pt}
  \begin{tabular}{@{}lcccccc@{}}
    \toprule
    & \multicolumn{2}{c}{Cell cost} & & \multicolumn{3}{c}{Action phase, Dense \vs FGA} \\
    \cmidrule(lr){2-3}\cmidrule(l){5-7}
    Policy & Comp. & Skip. & Skip (\%) & Latency (ms) & FLOPs & Latency \\
    \midrule
    LingBot-VA & 1.050 & 0.054 & 53.9 & 3{,}842 $\to$ 2{,}841 & 1.90$\times$ & 1.35$\times$ \\
    Fast-WAM & 1.065 & 0.239 & 57.0 & 761 $\to$ 533 & 1.67$\times$ & 1.43$\times$ \\
    PFD & 1.065 & 0.239 & 56.4 & 764 $\to$ 541 & 1.66$\times$ & 1.41$\times$ \\
    RIFT & 1.064 & 0.234 & 58.9 & 784 $\to$ 564 & 1.73$\times$ & 1.39$\times$ \\
    \bottomrule
  \end{tabular}
\end{table}

\paragraph{Latency.}
Two parts of the gate cost more in latency than in FLOPs.
First, the fingerprint launches the self-attention kernels and reads their weights in every gated cell, whether the cell is skipped or not.
Second, our implementation makes each gate decision on the host, which adds one device-to-host synchronization per gated cell.
C$^3$ache avoids both costs by fixing its schedule before each call, but a fixed schedule cannot adapt to the context of each chunk.
On LingBot-VA, this costs C$^3$ache 9.3--9.7\,pp of success rate relative to dense inference on LIBERO, whereas FGA stays within 1.6\,pp (\cref{sec:main_results}).
The same holds end to end: in the closed-loop run, C$^3$ache's calls are faster, but it lengthens episodes by 1.77 chunks on average against 0.17 for FGA, so FGA has the shorter median inference time per episode.
The two methods are also complementary: on Fast-WAM, FGA gates the blocks in the denoising steps that C$^3$ache does not reuse and raises its speedup further (\cref{sec:analysis}).
FGA's contribution is therefore acceleration that stays reliable across both AR and non-AR WAMs.
Making one decision per denoising step on the device, or capturing one CUDA graph per skip pattern, would remove much of this cost, and we leave this to future work.

\section{Real-world experiments}
\label{sec:supp_real}

We deploy FGA on an AgileX Piper 6-DoF arm with two Intel RealSense D405 cameras, one on the wrist and one fixed (\cref{fig:supp_real_rollout}).
The task is to pick up a pen and put it into a box (``pick up the pen and put it into the box'').
We fine-tune $\pi_{0.5}$~\cite{intelligence2025pi_} on 10 demonstrations for 2{,}000 steps and use it as the dense policy.
FGA starts from this checkpoint and is fine-tuned for 1{,}000 steps with the hyperparameters of \cref{tab:supp_hparams}, training the self-attention of the action expert as for HY-VLA.
The gate covers 180 cells per call, the 18 blocks of the action expert at each of the 10 denoising steps, with $\tau_{\mathrm{floor}} = 0.581$.
Each call predicts 50 end-effector actions, of which the robot executes the first 20 before the next call.
The policy runs on a remote A100 server, and every trial starts from the start pose of the demonstrations.
Over 10 trials per policy, FGA completes 10/10 trials against 10/10 for dense inference, while skipping 25.1\% of all cells over its episodes.

\end{document}